\RequirePackage{fix-cm}
\documentclass[]{interact}
\usepackage{mathtools}
\usepackage{longtable,tabularx,array,multirow}
\usepackage{xurl,etoolbox,needspace}
\usepackage{placeins}
\usepackage{natbib}
\bibpunct[, ]{(}{)}{,}{a}{}{,}

\usepackage{newtxmath}
\usepackage[no-math]{fontspec}
\usepackage{bm}
\usepackage[mathlines]{lineno}

\newcommand{\R}{\mathbb{R}}

\newcolumntype{Y}{>{\raggedright\arraybackslash}X}
\let\subsectionafterfigure\subsection
\makeatletter
\patchcmd{\@maketitle}{\vskip17pt\relax}{}{}{}
\patchcmd{\@maketitle}{\vskip17pt
    {\receivedfont{\bfseries ARTICLE HISTORY\\}\@received\par}}{}{}{\PackageError{sample}{Cannot suppress production history}{}}
\newenvironment{inlinetable}
  {\par\addvspace{8pt}\noindent\begin{minipage}{\linewidth}\def\@captype{table}\setlength{\tabledim}{0pt}}
  {\end{minipage}\par\addvspace{8pt}}
\makeatother

\BeforeBeginEnvironment{equation}{\begin{linenomath}}
\AfterEndEnvironment{equation}{\end{linenomath}}
\BeforeBeginEnvironment{align}{\begin{linenomath}}
\AfterEndEnvironment{align}{\end{linenomath}}

\makeatletter
\patchcmd{\@maketitle}{\vspace*{36pt}}{\vspace*{10pt}}{}{\PackageError{preview}{Title patch failed}{}}
\patchcmd{\@maketitle}{\vskip13pt}{\vskip8pt}{}{}
\patchcmd{\@maketitle}{\vskip13pt}{\vskip8pt}{}{}
\patchcmd{\@maketitle}{\vskip13pt}{\vskip8pt}{}{}
\def\abstractfont{\fontsize{9.5}{11.5}\selectfont\leftskip0pt\rightskip0pt}
\def\keywordfont{\fontsize{9.5}{11.5}\selectfont\leftskip0pt\rightskip0pt}
\renewenvironment{abstract}{\par\addvspace{0pt}\abstractfont\noindent{\bfseries\abstractname\\}\ignorespaces}{\par\addvspace{7pt}\@endparenv}
\renewenvironment{keywords}{\par\addvspace{7pt}\keywordfont\noindent{\bfseries\keywordsname\\}\ignorespaces}{\par\addvspace{7pt}\@endparenv}
\patchcmd{\section}{-26pt \@plus-4pt \@minus-2pt}{-18pt \@plus-1pt \@minus-1pt}{}{\PackageError{preview}{Section lead patch failed}{}}
\patchcmd{\section}{13pt}{7pt}{}{\PackageError{preview}{Section trailing patch failed}{}}
\patchcmd{\subsection}{-24pt \@plus-3pt \@minus-2pt}{-14pt \@plus-1pt \@minus-1pt}{}{\PackageError{preview}{Subsection lead patch failed}{}}
\let\subsectionafterfigure\subsection
\patchcmd{\subsectionafterfigure}{-14pt \@plus-1pt \@minus-1pt}{-7pt}{}{}
\appto{\normalsize}{\abovedisplayskip7pt plus1pt minus1pt\belowdisplayskip7pt plus1pt minus1pt\abovedisplayshortskip4pt plus1pt minus1pt\belowdisplayshortskip4pt plus1pt minus1pt}
\renewenvironment{inlinetable}
  {\begin{table}[!htbp]\setlength{\tabledim}{0pt}}
  {\end{table}}

\makeatother

\makeatletter
\patchcmd{\normalsize}{\@xipt\@xiiipt}{\@xipt{14.3}}{}{\PackageError{preview}{Normal leading patch failed}{}}
\patchcmd{\small}{\@xpt{11}}{\@xpt{12.5}}{}{\PackageError{preview}{Small leading patch failed}{}}
\def\abstractfont{\fontsize{11}{14.3}\selectfont\leftskip0pt\rightskip0pt}
\def\keywordfont{\fontsize{10}{13}\selectfont\leftskip0pt\rightskip0pt}
\def\figcaptionfont{\fontsize{9}{11.8}\selectfont}
\def\fignumfont{\fontsize{9}{11.8}\selectfont\bfseries}
\def\tablecaptionfont{\fontsize{9}{11.8}\selectfont\leftskip\tabledim\rightskip\tabledim}
\def\tablenumfont{\fontsize{9}{11.8}\selectfont\bfseries}
\def\tablefont{\fontsize{9}{11.5}\selectfont}
\def\tabnotefont{\fontsize{9}{11.5}\selectfont}
\makeatother

\makeatletter
\def\ftype@ddoalgorithm{4}
\def\fps@ddoalgorithm{tb}
\def\ext@ddoalgorithm{loa}
\newenvironment{ddoalgorithm}{\@float{ddoalgorithm}}{\end@float}
\makeatother
\usepackage[hidelinks,unicode]{hyperref}
\hypersetup{pdfauthor={Rencai Xu, Changqing Lu, Pei Nie},pdftitle={Dual-distance optimization for geographically and temporally neural network weighted regression in surface-ocean pCO2 prediction}}
\begin{document}
\raggedbottom
\articletype{PREPRINT}

\title{Dual-distance optimization for geographically and temporally neural network weighted regression in surface-ocean pCO\textsubscript{2} prediction}
\author{
\name{Rencai Xu\textsuperscript{1}, Changqing Lu\textsuperscript{2} and Pei Nie\textsuperscript{1,*}\thanks{*Corresponding author: Pei Nie. Email: niepei@usc.edu.cn.\newline
Email addresses: 20242008210543@stu.usc.edu.cn (Rencai Xu); changqinglu@csu.edu.cn (Changqing Lu).}}
\affil{\textsuperscript{1}School of Computer Science, University of South China, Hengyang, China\\
\textsuperscript{2}School of Mathematics and Statistics, Central South University, Changsha, China}
}

\maketitle

\begin{abstract}
Accurate reconstruction of surface-ocean partial pressure of carbon dioxide (pCO\textsubscript{2}) is important for estimating air--sea CO\textsubscript{2} exchange. With limited and unevenly distributed observations, local prediction requires appropriate weights for the available observations. Geographically and temporally neural network weighted regression (GTNNWR) learns weights from spatial and temporal information, then uses them to adjust regression coefficients. However, geographic distance and elapsed time do not explicitly describe seasonal or environmental similarity. To improve prediction, this study incorporates seasonal periodicity and environmental similarity into distance calculations to develop the dual-distance optimization model DDO-GTNNWR. Temporal dissimilarity combines seasonal phase with elapsed time, while spatial dissimilarity combines geographic distance with covariate dissimilarity. The model learns combination coefficients from target features, allowing the relative contributions of these components to vary across targets. Tests used North Pacific surface-ocean pCO\textsubscript{2} observations under spatial and random holdout. Mean root mean squared error and mean absolute error were lower than those of all four baselines under both schemes. Under spatial holdout, mean absolute error was 9.7\% lower than that of GTNNWR. The approach also has potential for modeling and predicting geographic processes with seasonal variation and spatial heterogeneity.
\end{abstract}
\section{Introduction}\label{sec:introduction}

Surface-ocean $p\mathrm{CO}_2$ is a key variable for estimating air--sea $\mathrm{CO}_2$ fluxes. Characterizing its spatiotemporal variability helps explain where and when the ocean takes up carbon dioxide \citep{Chau2022}. Temperature, biological activity, and ocean mixing jointly influence surface-ocean $p\mathrm{CO}_2$, but their relative contributions vary across regions and seasons. In other words, relationships between these environmental variables and $p\mathrm{CO}_2$ may also vary across space and time. Uneven coverage across ship routes and seasons makes these local relationships harder to estimate \citep{Heimdal2024}.

This variation in local relationships is also relevant to air pollution, urban transport, and housing prices \citep{Yin2024}. The relationship between emissions and pollutant concentrations may vary with meteorological and topographic conditions. The association between the built environment and transport demand may likewise differ across urban areas and travel periods. In each case, a single set of global coefficients can obscure local differences. Local regression estimates coefficients for individual targets. Its effectiveness therefore depends on which observations are relevant to each target and how much they contribute to the estimate.

Geographically Weighted Regression (GWR) uses local observations to estimate regression relationships at different locations \citep{Brunsdon1996,Fotheringham2002}. When these relationships also vary over time, Geographically and Temporally Weighted Regression (GTWR) includes temporal information in local estimation \citep{Huang2010}. Multiscale extensions allow different variables to have different spatial or spatiotemporal ranges of influence \citep{Fotheringham2017,Wu2019}. These methods use distance information to assign weights to observations. However, observations at similar distances or time gaps can still differ in their relevance to a target.

For a seasonal process, an observation from the same season in a previous year may be more informative than a recent observation from another season. Circular statistics represents positions within a cycle through seasonal phase \citep{Mardia2000}. Phase alone, however, cannot distinguish the same month last year from that month several years earlier. For local weighting, the question is how much weight to give a neighbor that matches the target in seasonal phase but lies farther away in time.

Spatial weighting faces a similar challenge. Geographically nearby observations do not necessarily share similar environmental conditions. Similarity and Geographically Weighted Regression (SGWR) and its extension use both geographic and attribute similarity to weight observations \citep{Lessani2024,Yu2025}. The relative importance of these two forms of similarity may vary with the target's environmental conditions.

Geographically Neural Network Weighted Regression (GNNWR) uses neural networks to learn spatial weighting \citep{Du2020}. Geographically and Temporally Neural Network Weighted Regression (GTNNWR) extends this approach by including temporal information \citep{Wu2021}. Later studies incorporate multiple distance measures and attribute similarity into learned weighting \citep{Ding2024,Wu2025a,WangHong2026}. In spatiotemporal prediction, seasonal phase and elapsed time describe temporal relationships, while geographic distance and covariate dissimilarity describe spatial relationships. This study asks how to combine these components to weight neighbors and adjust their relative contributions according to target features.

To address these requirements, this study proposes Dual-Distance Optimization for Geographically and Temporally Neural Network Weighted Regression (DDO-GTNNWR). Temporal dissimilarity combines seasonal phase and elapsed time, while spatial dissimilarity combines great-circle distance and covariate dissimilarity derived from learned embeddings. Both sets of combination coefficients are generated from target features, allowing the contributions of the components to vary across targets. Compared with existing spatially adaptive approaches, the model adjusts both temporal and spatial combinations according to the target. The two dissimilarities and the spatiotemporal information for each target--neighbor pair jointly determine neighbor weights. These weights support the neural predictor and local ridge regression, whose outputs are combined by a learned gate. Under spatial holdout, mean absolute error (MAE) was 9.7\% lower than that of GTNNWR, and MAE was lower than all four baselines in every evaluation group.

The remainder of this paper is organized as follows. Section~\ref{sec:related-work} reviews spatial and temporal weighting and machine-learning approaches to surface-ocean pCO\textsubscript{2} reconstruction. Section~\ref{sec:methodology} presents DDO-GTNNWR, and Section~\ref{sec:data-experiments} describes the study area, data, and experimental design. Section~\ref{sec:results} reports the prediction results and examines adaptive weighting. Section~\ref{sec:discussion} discusses the findings and application conditions. Finally, Section~\ref{sec:conclusions} summarizes the conclusions.

\section{Related work}\label{sec:related-work}

\subsection{Spatial weighting}

Local regression uses a kernel function to convert distance into observation weights, with bandwidth controlling how rapidly weights decrease \citep{Brunsdon1996,Fotheringham2002}. Improvements along this line have focused on two aspects: changing the distance measure and adjusting the range of local relationships. Road-network distance and travel time provide alternatives to Euclidean distance for describing proximity shaped by transport infrastructure \citep{Lu2014}. Variable-specific bandwidths allow relationships to operate over different ranges, and subsequent work has improved their joint calibration \citep{Fotheringham2017,Wu2019,YuFotheringham2025}. These methods, however, still use kernel functions whose forms are specified in advance.

Against this background, GNNWR and GTNNWR feed distances into neural networks to learn the mapping from distance to coefficient-correction weights \citep{Du2020,Wu2021}. The inputs have also expanded. The multiple-distance model osp-GNNWR learns combinations of distance measures from data \citep{Ding2024}. Gridded spatiotemporal neural network weighted regression (GSTNNWR) uses a fixed reference grid. Observation-to-grid distances, year, and seasonal position are supplied together as network inputs \citep{Liu2024GSTNNWR}. These methods can learn complex distance--weight relationships, but the distance inputs do not directly represent environmental similarity.

To include environmental similarity, researchers have introduced covariate differences into weighting. The gradient-descent extension of SGWR (SGWR-GD) adds a separate bandwidth for attribute similarity. It jointly estimates the geographic bandwidth, attribute bandwidth, and mixing parameter \citep{Yu2025}. However, the mixing parameter is shared across all targets. Context-Attention Geographically Weighted Regression (CatGWR) uses attention to assess context similarity and multiplies it by geographic weights. A multilayer perceptron then generates multiplicative corrections to global regression coefficients \citep{Wu2025a}. Similarity-weighted and geographically weighted regression using neural networks (\mbox{SGNNWR}) uses branch attention to combine geographic and attribute kernels locally \citep{WangHong2026}. Their relative contributions can therefore vary with the target. Spatial weighting has developed from relying on distance to incorporating covariate differences and allowing their relative contributions to vary across targets.

\subsection{Temporal weighting}

Temporal weighting needs to consider two types of information: elapsed time between observations and their phase within a cycle. Early work addressed the former. GTWR uses temporal proximity together with geographic distance to construct spatiotemporal weights \citep{Huang2010}. Later research restricts the available observations to records collected on or before the target date \citep{Zhang2021}. These methods use elapsed time to describe temporal proximity and restrict which observations are available. Elapsed time itself, however, does not directly represent the recurrence of seasons across years.

Other studies introduce seasonal variation through regression terms or transformations of the response series. Fourier and trend terms represent periodic and long-term changes, respectively \citep{Taylor2018}. Seasonally differenced geographically and temporally weighted regression (SD-GTWR) instead applies seasonal differencing to the response series \citep{Ge2016}. These methods account for seasonal structure during fitting, but representing seasonal variation does not directly assign weights according to seasonal similarity. For example, SD-GTWR still calculates neighbor weights using spatiotemporal distance and a kernel function after applying seasonal differencing.

For seasonality to enter weighting directly, it must be included in the temporal comparison between observations. Circular distance measures phase differences from positions within a cycle while preserving continuity across the cycle boundary \citep{Jammalamadaka2001}. Geographically and cycle-temporally weighted regression (GcTWR) separates dates into within-year positions and years. It calculates within-year date differences and year differences separately. Scale parameters then combine these two distances with spatial distance to construct spatiotemporal weights \citep{Du2018GcTWR}. This allows both within-year and between-year information to contribute to weighting. However, the coefficients combining the two temporal components are shared across targets, so their relative contributions do not adjust to target features.

Taken together, these studies have achieved local combinations of geographic and covariate information, as well as joint learning of temporal and spatial information. However, they do not explicitly generate two sets of coefficients from target features to adjust both combinations. One combines seasonal phase with elapsed time; the other combines geographic distance with covariate dissimilarity. For processes with seasonal variation and environmental differences, how both combinations should adapt to the target and jointly determine observation weights remains to be examined.

\subsection{Machine-learning reconstruction of surface-ocean pCO\textsubscript{2}}

Surface-ocean pCO\textsubscript{2} reconstruction uses limited observations to estimate values at unobserved locations and times. Neural networks and tree-based models have been used to learn nonlinear relationships between environmental variables and pCO\textsubscript{2}. \citet{Landschutzer2013} combined self-organizing maps with a feed-forward neural network (FNN) to reconstruct monthly Atlantic surface-ocean pCO\textsubscript{2} distributions and their seasonal and interannual variability. \citet{Liu2024GSTNNWR} compared random forest (RF), FNN, and GSTNNWR for estimating North Pacific pCO\textsubscript{2}. In sampling simulation experiments, \citet{Heimdal2024} used an XGBoost-based pCO\textsubscript{2}-residual reconstruction method. They found that additional winter sampling and sampling across latitudes reduced reconstruction bias.

These studies show that reconstruction performance depends on both the learned relationships between environmental variables and pCO\textsubscript{2} and the spatial and seasonal coverage of observations. This connects to the weighting problems discussed in the preceding two subsections. Available observations come from different seasons and environmental conditions, so their relevance varies with the target. Standard FNN, RF, and XGBoost models predict directly from input features without explicitly comparing seasonal, geographic, and environmental differences between a target and its neighbors. Determining how these differences should influence each neighbor's contribution provides a specific link between nonlinear prediction and local weighting.

\section{Methodology}\label{sec:methodology}

\begin{figure}[!htbp]\centering
  \includegraphics[width=\linewidth]{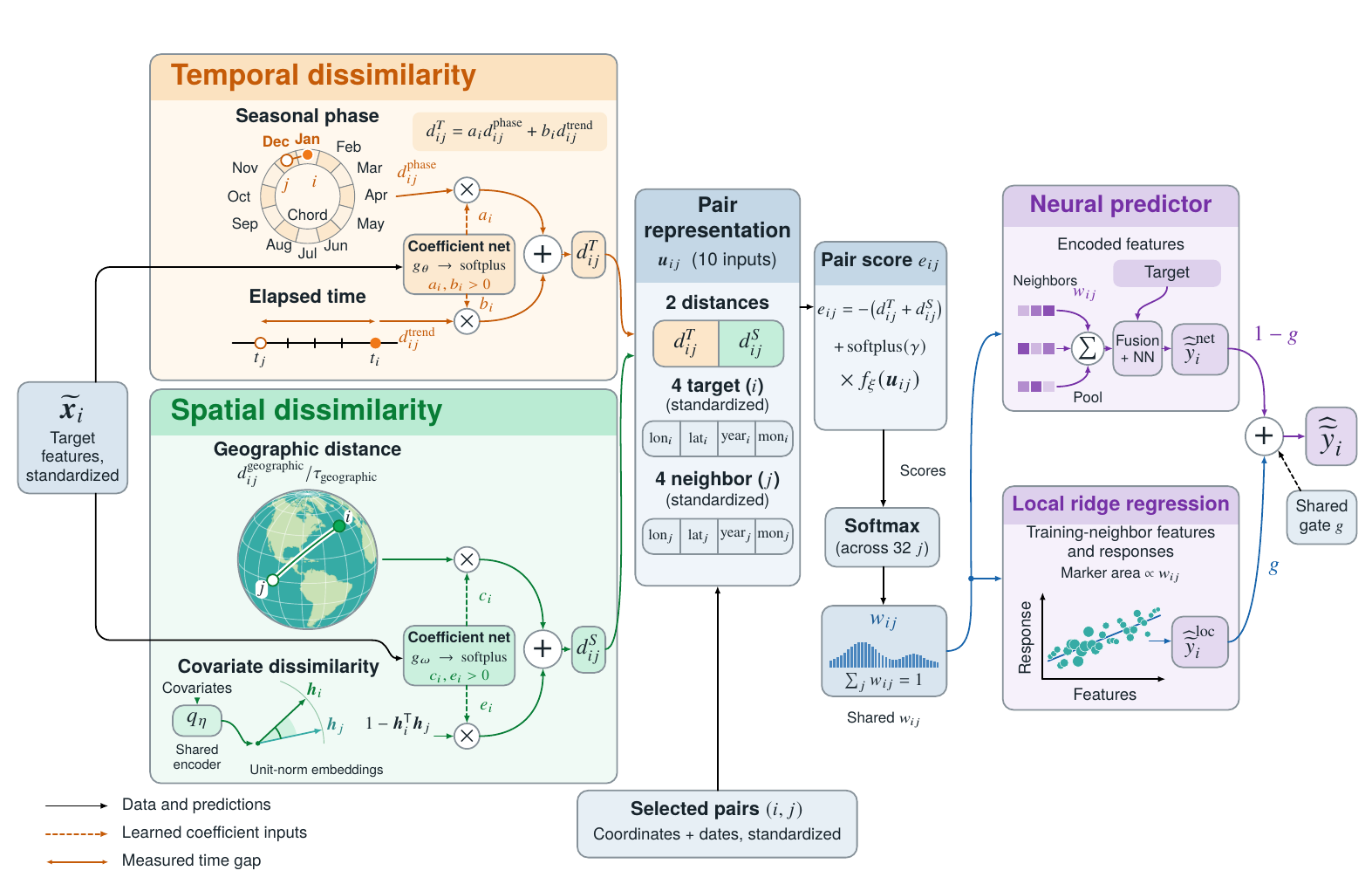}
  \caption{DDO-GTNNWR prediction for one target. Training neighbors are selected using great-circle distance and elapsed time (Equation~\eqref{eq:a6-candidate-score}). Target features determine the coefficients of the temporal and spatial dissimilarities. The two dissimilarities and eight standardized coordinate and date values form the ten-dimensional pair input. Scores are normalized over the 32 selected neighbors (Equations~\eqref{eq:pairwise-vector}--\eqref{eq:neighbor-weights}). The resulting weights are shared by the neural predictor and local ridge regression; a learned gate combines their standardized predictions. Solid arrows show forward data flow, dashed arrows supply learned coefficients, and the double-headed arrow denotes a time interval. The geometry, feature tiles, weight bars, and regression sketch illustrate the computations.}
  \label{fig:framework}
\end{figure}

Figure~\ref{fig:framework} shows how we predict $p\mathrm{CO}_2$ at one target. We define the temporal and spatial dissimilarities before describing neighbor selection and weighting. During prediction, we first select 32 training observations using great-circle distance and elapsed time, then compute these dissimilarities for the selected pairs. The target's features determine the coefficients in the temporal and spatial dissimilarities. A shared network scores each selected neighbor using these dissimilarities and the coordinates and dates of the pair. The neural predictor and the local ridge regression use the resulting neighbor weights. A gate shared across targets combines their predictions.

\subsection{Problem formulation}

Let $\mathcal{D}=\{(\bm{x}_i,y_i)\}_{i=1}^{n}$ be a set of $n$ observations, where $\bm{x}_i=(x_{i1},\ldots,x_{ip})^{\mathsf T}$ contains the $p$ predictors and $y_i$ is the response. The location $\bm{s}_i=(\lambda_i,\phi_i)$ and time index $t_i$ (in months) identify each observation in space and time. For a held-out target, we use its predictors and the observed responses of its selected training neighbors. Training observations may precede or follow the target month.

The local regression branch allows the intercept and slopes to vary across targets. In the original measurement units, the local relationship is
\begin{equation}
  \postdisplaypenalty=10000
  y_i=\beta_{0i}+\sum_{k=1}^{p}\beta_{ki}x_{ik}+\varepsilon_i,
  \label{eq:local-model}
\end{equation}
where $\beta_{0i}$ is the local intercept, $\beta_{ki}$ is the coefficient of predictor $k$ at target $i$, and $\varepsilon_i$ is the error term. The standardized predictor vector $\widetilde{\bm{x}}_i$ contains the target's location, time, and covariates. Section~\ref{sec:neighbor-selection} defines the standardization of predictors and responses.

Following the distance-learning approach of \citet{Kulis2013}, we jointly learn the covariate embedding and the coefficients that combine the temporal and spatial dissimilarity components. The coefficients depend on the target. Exchanging the roles of the two observations can therefore change both their temporal and their spatial dissimilarity. Sections~\ref{sec:temporal-dissimilarity} and~\ref{sec:spatial-dissimilarity} define these dissimilarities.

\subsection{Target-conditioned phase--trend temporal dissimilarity}\label{sec:temporal-dissimilarity}

Time advances from month to month and year to year, while seasonal conditions recur. We use elapsed time and seasonal phase to describe the temporal difference between two observations. To represent seasonal phase, we first map each month onto the unit circle \citep{Mardia2000,Jammalamadaka2001}:
\begin{equation}
  \postdisplaypenalty=10000
  \bm{\psi}(t_i)=
  \left[\cos\!\left(\frac{2\pi t_i}{T}\right),
        \sin\!\left(\frac{2\pi t_i}{T}\right)\right],
  \label{eq:phase-embedding}
\end{equation}
where $\bm{\psi}(t_i)\in\R^2$ gives the position of month $t_i$ on the unit circle, and $T=12$ months is the seasonal period. We then compute the chord length between the two points on the unit circle. Dividing this length by its maximum value of 2 gives the phase dissimilarity:
\begin{equation}
  \postdisplaypenalty=10000
  d_{ij}^{\mathrm{phase}}
  = \frac{1}{2}\left\|\bm{\psi}(t_i)-\bm{\psi}(t_j)\right\|_2,
  \label{eq:phase-distance}
\end{equation}
where $d_{ij}^{\mathrm{phase}}$ denotes the phase dissimilarity between target observation $i$ and candidate training observation $j$, and $\|\cdot\|_2$ denotes the Euclidean norm.

We calculate the absolute time gap between the two observations in months. Dividing this gap by the number of months between the earliest and latest training observations gives the elapsed-trend dissimilarity:
\begin{equation}
  \postdisplaypenalty=10000
  d_{ij}^{\mathrm{trend}}
  = \frac{|t_i-t_j|}{T_{\mathrm{span}}},
  \label{eq:trend-distance}
\end{equation}
where $d_{ij}^{\mathrm{trend}}$ denotes the elapsed-trend dissimilarity between observations $i$ and $j$. The absolute time gap $|t_i-t_j|$ and the training time span $T_{\mathrm{span}}$ are both measured in months. The value of $T_{\mathrm{span}}$ is fixed during validation and testing.

For target $i$ and neighbor $j$, we combine seasonal phase and elapsed time to obtain the temporal dissimilarity:
\begin{equation}
  \postdisplaypenalty=10000
  d_{ij}^{T}
  = a_i d_{ij}^{\mathrm{phase}}
  + b_i d_{ij}^{\mathrm{trend}},
  \label{eq:temporal-fusion}
\end{equation}
where $a_i$ and $b_i$ are the two positive coefficients given by $(a_i,b_i)=\operatorname{softplus}(g_\theta(\widetilde{\bm{x}}_i))+10^{-4}$. The temporal coefficient network $g_\theta$ takes the standardized target features $\widetilde{\bm{x}}_i$ as input, and $\theta$ denotes its trainable parameters. All neighbors of target $i$ share these two coefficients. Observations from the same calendar month in different years have identical seasonal phase, so their phase dissimilarity is zero. Their elapsed-trend dissimilarity is positive. Since its coefficient is also positive, the combined temporal dissimilarity remains greater than zero. Supplementary Figure~S1 illustrates both components.

\subsection{Target-conditioned spatial dissimilarity}\label{sec:spatial-dissimilarity}

We describe spatial dissimilarity using geographic separation and differences in the observed covariates. Tobler's first law of geography motivates the geographic term by relating proximity to similarity \citep{Tobler1970}. We use the Haversine formula to calculate the great-circle distance $d_{ij}^{\mathrm{geo}}$ between observations $i$ and $j$:
\begin{equation}
  \postdisplaypenalty=10000
  d_{ij}^{\mathrm{geo}} = 2R\arcsin\sqrt{q_{ij}},
  \label{eq:haversine}
\end{equation}
where $R$ is the mean radius of the Earth and $q_{ij}=\sin^2\!\left(\frac{\phi_i-\phi_j}{2}\right)+\cos\phi_i\cos\phi_j\sin^2\!\left(\frac{\lambda_i-\lambda_j}{2}\right)$. The symbols $\phi$ and $\lambda$ denote latitude and longitude, respectively, both in radians.

Geographic distance alone does not describe differences in environmental conditions. We represent the environmental and seasonal covariates of observations $i$ and $j$ by unit vectors $\bm{h}_i$ and $\bm{h}_j$. Their cosine dissimilarity gives the covariate dissimilarity \citep{Salton1975}:
\begin{equation}
  \postdisplaypenalty=10000
  d_{ij}^{\mathrm{att}}=1-\bm{h}_i^{\mathsf T}\bm{h}_j,
  \label{eq:attribute-distance}
\end{equation}
where $\bm{h}_i=q_\eta(\widetilde{\bm{x}}_i)/\|q_\eta(\widetilde{\bm{x}}_i)\|_2$ is the normalized embedding, and $\bm{h}_j$ is computed in the same way. The encoder $q_\eta$ maps the environmental and seasonal components of $\widetilde{\bm{x}}_i$ using trainable parameters $\eta$ shared by both observations. Their inner product is the cosine similarity. We clip the computed dissimilarity to $[0,2]$ for numerical stability.

Combining the scaled geographic distance with covariate dissimilarity gives the spatial dissimilarity between target $i$ and neighbor $j$:
\begin{equation}
  \postdisplaypenalty=10000
  d_{ij}^{S}
  = c_i \frac{d_{ij}^{\mathrm{geo}}}{\tau_{\mathrm{geo}}}
  + e_i\,d_{ij}^{\mathrm{att}},
  \label{eq:spatial-fusion}
\end{equation}
where $c_i$ and $e_i$ are the two positive coefficients given by $(c_i,e_i)=\operatorname{softplus}(g_\omega(\widetilde{\bm{x}}_i))+10^{-4}$. The spatial coefficient network $g_\omega$ uses the same target vector $\widetilde{\bm{x}}_i$, and $\omega$ denotes its trainable parameters. All selected neighbors of target $i$ share these two coefficients. The geographic distance scale $\tau_{\mathrm{geo}}$ is estimated from the training data and remains fixed during validation and testing. Supplementary Figure~S2 illustrates the two spatial components.

\subsection{Selecting and weighting training neighbors}\label{sec:neighbor-selection}
\begingroup

For each target, we first rank candidate training observations by great-circle distance and elapsed time and select the 32 with the lowest scores. This selection fixes the observations available to both predictors. We then assign weights within that neighborhood using seasonal phase, covariate dissimilarity and the geographic and temporal information for each pair.

Neighbor selection uses the original coordinates and dates; neural networks use standardized predictors. Within each fold, we first fill missing predictor values with their training medians, then standardize each predictor as
\begin{equation}
  \postdisplaypenalty=10000
  \widetilde{x}_{ik}=\frac{x_{ik}-\mu_k}{\sigma_k}.
  \label{eq:a6-feature-scale}
\end{equation}
We apply the same transformation to the response:
\begin{equation}
  \postdisplaypenalty=10000
  \widetilde y_i=\frac{y_i-\mu_y}{\sigma_y},
  \label{eq:a6-response-scale}
\end{equation}
where a tilde denotes a standardized value. The quantities $\mu_k$ and $\sigma_k$ are the training mean and standard deviation of predictor $k$, while $\mu_y$ and $\sigma_y$ are the corresponding training statistics for the response. We use these same values for validation and testing.

For target $i$, the ranking score of each candidate training observation is
\begin{equation}
  \postdisplaypenalty=10000
  r_{ij}
  = \frac{d_{ij}^{\mathrm{geo}}}{\tau_{\mathrm{geo}}}
    + d_{ij}^{\mathrm{trend}},
  \label{eq:a6-candidate-score}
\end{equation}
where $r_{ij}$ is the ranking score for candidate observation $j$ relative to target $i$. A lower score indicates greater overall proximity in space and time. The 32 observations with the lowest scores form the neighborhood $\mathcal{N}_i^{-}$. The superscript $-$ indicates that the target itself is excluded. The phase and covariate components enter the subsequent weighting, with the selected neighborhood held fixed.

For each selected neighbor $j$, we use $(a_i,b_i)$ from Section~\ref{sec:temporal-dissimilarity} to compute temporal dissimilarity $d_{ij}^{T}$ and $(c_i,e_i)$ from Section~\ref{sec:spatial-dissimilarity} to compute spatial dissimilarity $d_{ij}^{S}$. We concatenate the two dissimilarities with the standardized coordinates and dates of the target and neighbor to form the input to the neighbor-scoring network:
\begin{equation}
  \postdisplaypenalty=10000
  \bm{u}_{ij}
  = \operatorname{Concat}\!\left(
      d_{ij}^{T}, d_{ij}^{S},
      \widetilde{\bm{s}}_i, \widetilde{\bm{s}}_j,
      \widetilde{\bm{t}}_i, \widetilde{\bm{t}}_j
    \right),
  \label{eq:pairwise-vector}
\end{equation}
where $\widetilde{\bm{s}}$ contains standardized longitude and latitude, and $\widetilde{\bm{t}}$ contains standardized year and month. The target and neighbor thus contribute four values each. The two dissimilarities bring the total to ten.

We start with the negative sum of the temporal and spatial dissimilarities. The network $f_\xi$ adds a learned correction to give the pair score $e_{ij}$:
\begin{equation}
  \postdisplaypenalty=10000
  e_{ij}=-\bigl(d_{ij}^{T}+d_{ij}^{S}\bigr)+\operatorname{softplus}(\gamma)\,f_\xi(\bm{u}_{ij}),
  \label{eq:neighbor-score}
\end{equation}
where $f_\xi$ has 32 hidden units and trainable parameters $\xi$. A learned scalar $\gamma$ controls the correction through $\operatorname{softplus}(\gamma)$. For target $i$, we normalize the scores over its selected neighbors to obtain the weight of neighbor $j$:
\begin{equation}
  \postdisplaypenalty=10000
  w_{ij}
  = \frac{\exp(e_{ij})}
         {\sum_{\ell\in\mathcal{N}_i^{-}}\exp(e_{i\ell})},
  \label{eq:neighbor-weights}
\end{equation}
where the denominator sums over all selected neighbors $\ell$ of target $i$. Both prediction branches use the same weights, which sum to one for each target.

\subsection{Prediction from the weighted neighborhood}

The two predictors use the same weighted neighborhood. The neural branch learns a nonlinear prediction from the target and neighbor features, while local ridge regression fits a local linear relationship using the neighbors' observed responses. In the neural branch, a shared encoder maps each standardized predictor vector $\widetilde{\bm{x}}_i$ to a 128-dimensional vector. We apply a linear transformation to each neighbor vector, take their weighted sum using $w_{ij}$ and project the result back to 128 dimensions. A learned scalar sigmoid gate controls how much of this vector is added to the target vector. A fully connected layer followed by layer normalization and a ReLU6 activation yields the 64-dimensional vector $\bm{f}_i$. Appending the target's standardized longitude and latitude gives the input to the neural predictor.
\begin{equation}
  \postdisplaypenalty=10000
  \widehat{\widetilde y}_i^{\mathrm{net}}
  = \operatorname{SWNN}\!\left(
      \operatorname{STPNN}\!\left(
        [\bm{f}_i,\widetilde{\bm{s}}_i]
      \right)
    \right),
  \label{eq:a6-neural}
\end{equation}
where the spatiotemporal proximity neural network (STPNN) maps the 66 inputs to 64 features. The spatially weighted neural network (SWNN) then maps these features to a single predicted $p\mathrm{CO}_2$ value on the standardized scale. The neighbor weights $w_{ij}$ have already been computed at this point.

For target $i$, let $X_i$ contain the standardized predictor vectors of its selected neighbors, and let $\widetilde{\bm{y}}_i$ contain their standardized responses. Their weights form the diagonal matrix $W_i=\operatorname{diag}(w_{ij}:j\in\mathcal{N}_i^{-})$. Subtracting the weighted means gives the centered matrix $X_i^c$ and response vector $\bm{y}_i^c$. The weighted ridge estimate of the standardized slope vector is
\begin{equation}
  \postdisplaypenalty=10000
  \widetilde{\bm{\beta}}_i
  = \bigl((X_i^c)^{\mathsf T}W_iX_i^c+\lambda_i^{\mathrm{ridge}}I\bigr)^{-1}
    (X_i^c)^{\mathsf T}W_i\bm{y}_i^c,
  \label{eq:local-ridge}
\end{equation}
where $I$ is the identity matrix and $\lambda_i^{\mathrm{ridge}}$ is the ridge penalty for target $i$. We use a base penalty of $10^{-3}$ and increase it if the target leverage calculated with this penalty exceeds 50. Let $\bar{\bm{x}}_i$ and $\bar y_i$ be the weighted means of the standardized neighbor predictors and responses. The unpenalized intercept is $\widetilde{\beta}_{0i}=\bar y_i-\bar{\bm{x}}_i^{\mathsf T}\widetilde{\bm{\beta}}_i$. The local prediction then follows the same linear form as Equation~\eqref{eq:local-model}:
\begin{equation}
  \postdisplaypenalty=10000
  \widehat{\widetilde y}_i^{\mathrm{loc}}=\widetilde{\beta}_{0i}+\sum_{k=1}^{p}\widetilde{\beta}_{ki}\widetilde{x}_{ik}.
  \label{eq:local-prediction}
\end{equation}

A learned gate combines the two predictions on the standardized response scale:
\begin{equation}
  \postdisplaypenalty=10000
  \widehat{\widetilde y}_i
  = (1-g)\widehat{\widetilde y}_i^{\mathrm{net}}
    + g\widehat{\widetilde y}_i^{\mathrm{loc}},
  \label{eq:prediction}
\end{equation}
where $g=\operatorname{sigmoid}(\eta_{\mathrm{loc}})$ and $\eta_{\mathrm{loc}}$ is a learned scalar shared across targets.

\subsection{Model training and evaluation}

For a batch of $B$ targets, we fit the model by minimizing
\begin{equation}
  \postdisplaypenalty=10000
  \mathcal{L}
  = \frac{1}{B}\sum_{i=1}^{B}(\widetilde y_i-\widehat{\widetilde y}_i)^2
    + \lambda_{\mathrm{s}}\mathcal{L}_{\mathrm{smooth}}
    - \lambda_{\mathrm{e}}\mathcal{H}_{w},
  \label{eq:total-loss}
\end{equation}
where the first term is the mean squared prediction error. The fixed, nonnegative coefficients $\lambda_{\mathrm{s}}$ and $\lambda_{\mathrm{e}}$ control spatial smoothness and neighbor-weight entropy; their values are given in Section~\ref{sec:baseline-metrics}. The smoothness term $\mathcal{L}_{\mathrm{smooth}}$ is a weighted average of Euclidean distances between the 64-dimensional STPNN outputs for targets in the batch. For targets $i$ and $k$, the weight is $\exp(-\|\bm{s}_i-\bm{s}_k\|_2/10)$, using coordinates in degrees, so nearby targets receive greater weight. The entropy term is $\mathcal{H}_w=-B^{-1}\sum_i\sum_{j\in\mathcal{N}_i^{-}}w_{ij}\log w_{ij}$. Its negative sign in the loss discourages the weights from concentrating on a single neighbor.

\newcounter{aSixAlgorithm}
\begin{ddoalgorithm}[!htb]
\begin{minipage}{\linewidth}
\small
\refstepcounter{aSixAlgorithm}\label{alg:a6-training}
\hrule\smallskip
\textbf{Algorithm \theaSixAlgorithm. DDO-GTNNWR training and prediction at held-out locations}\par
\smallskip
\textit{Input.} Grid-month observations $\mathcal D$ and the training, validation and test locations for one split.\par
\textit{Output.} Test predictions $\widehat y_i$ in $\mu\mathrm{atm}$ and test $R^2$, RMSE and MAE.\par
\smallskip\hrule\smallskip
\begin{enumerate}
\setlength{\itemsep}{1pt}\setlength{\parsep}{0pt}\setlength{\parskip}{0pt}
\item \textbf{Preprocess.} Use the training observations to estimate feature medians, feature and response means and standard deviations, $T_{\mathrm{span}}$ and $\tau_{\mathrm{geo}}$. Keep them fixed throughout the split (Eqs.~\eqref{eq:a6-feature-scale} and~\eqref{eq:a6-response-scale}).
\item \textbf{Select neighbors.} For every target $i$, retain the 32 training observations with lowest $r_{ij}$ in Eq.~\eqref{eq:a6-candidate-score}, excluding $i$ itself.
\item \textbf{Weight neighbors.} From the standardized target vector $\widetilde{\bm{x}}_i$, obtain $(a_i,b_i)$ and $(c_i,e_i)$ for $d_{ij}^{T}$ and $d_{ij}^{S}$ (Eqs.~\eqref{eq:temporal-fusion} and~\eqref{eq:spatial-fusion}). Score these dissimilarities and both observations' standardized coordinates, years and months (ten inputs). Apply softmax over $\mathcal N_i^{-}$ to obtain $w_{ij}$ (Eqs.~\eqref{eq:pairwise-vector}--\eqref{eq:neighbor-weights}).
\item \textbf{Predict.} Use $w_{ij}$ to pool neighbor features and to fit the local ridge regression to the neighbors' standardized responses. Append the target's two standardized coordinates to the 64 fused features for neural prediction. Combine both branches with $g$ (Eqs.~\eqref{eq:a6-neural}--\eqref{eq:prediction}).
\item \textbf{Train and validate.} Each epoch, apply steps 3--4 to each training mini-batch and take one Adam step on Eq.~\eqref{eq:total-loss}. Then fix the parameters and evaluate validation RMSE in $\mu\mathrm{atm}$ using steps 3--4. Save a checkpoint at each new minimum. Stop after 120 epochs without improvement or at epoch 600.
\item \textbf{Test.} Restore the lowest-RMSE checkpoint. With parameters fixed, apply steps 3--4 to the test targets. Convert the predictions back to the original units and compute the test metrics.
\end{enumerate}
\smallskip\hrule
\end{minipage}
\end{ddoalgorithm}

\Needspace{12\baselineskip}
We optimize this objective with Adam using batches of 256 targets, a base learning rate of $3\times10^{-4}$ and weight decay of $10^{-4}$. After a 50-epoch warm-up, we use cosine annealing with warm restarts. We use the ten-group spatial partition described in Section~\ref{sec:spatial-validation}. Each split uses one group for testing, one for validation and eight for training. We train for up to 600 epochs and stop after 120 consecutive epochs without improvement in validation RMSE. We select the checkpoint with the lowest validation RMSE. For validation and testing, we convert each prediction back to the original response scale using $\widehat{y}_i=\mu_y+\sigma_y\widehat{\widetilde y}_i$. For the eight spatial groups used for evaluation, we report the coefficient of determination ($R^2$), root mean squared error (RMSE) and mean absolute error (MAE). Algorithm~\ref{alg:a6-training} gives the procedure for one spatial split.

\endgroup

\FloatBarrier
\section{Data and experimental design}\label{sec:data-experiments}

\subsection{Study area and data}\label{sec:observations}

\begin{figure}[!htbp]\centering
\includegraphics[width=\linewidth]{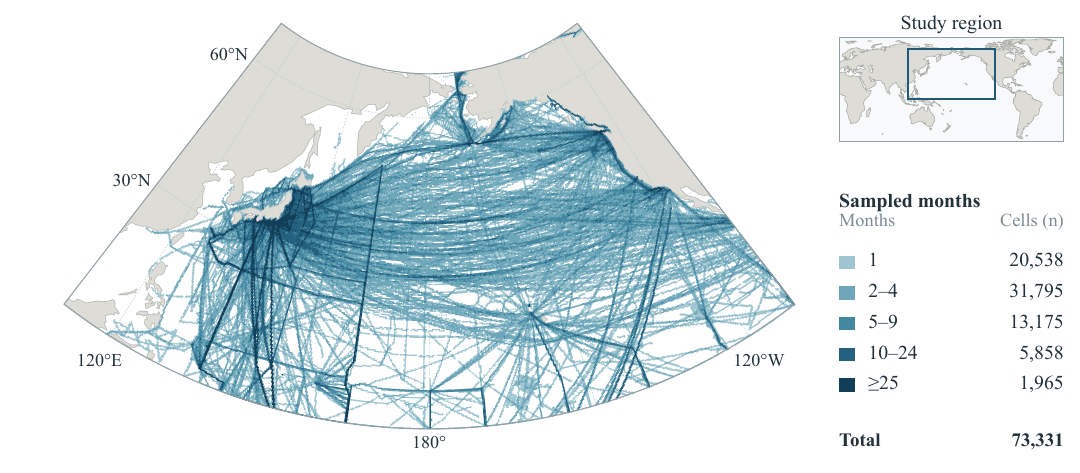}
\caption{North Pacific study area and sampling distribution. Colors indicate the number of months with observations at each 0.25\ensuremath{^\circ} grid cell during the study period. Counts on the right sum to 73,331 cells. The inset locates the study area in the Pacific. Land outlines are from Natural Earth.}\label{fig:sampling}
\end{figure}

The study area lies in the North Pacific, extending from near the equator to approximately 70\ensuremath{^\circ}N (Figure~\ref{fig:sampling}). The North Pacific is an important region of oceanic uptake of atmospheric CO\textsubscript{2}, and its carbon exchange is influenced by a complex marine environment. Ocean currents, temperature, salinity, and biological activity vary across regions and seasons, producing marked spatiotemporal variation in surface-ocean pCO\textsubscript{2} \citep{Liu2024GSTNNWR}. Understanding air--sea carbon exchange under these changing conditions requires information on the spatial distribution of surface-ocean pCO\textsubscript{2} and its variation over time. We therefore reconstruct surface-ocean pCO\textsubscript{2} from shipboard observations in the North Pacific to evaluate DDO-GTNNWR.

The experiments use shipboard records from SOCAT v2022 for July 1997--December 2020 \citep{Bakker2016,Bakker2022}. After converting CO\textsubscript{2} fugacity to partial pressure \citep{Weiss1974}, we averaged observations by month within 0.25\ensuremath{^\circ} $\times$ 0.25\ensuremath{^\circ} grid cells. This yielded 363,344 grid-month records at 73,331 locations. Sampling was concentrated along ship routes, with 1--192 observed months per location. Of these locations, 20,538 had records for only one month over the study period. Figure~\ref{fig:sampling} shows their spatial coverage.

Sea-surface temperature, sea-surface salinity, and chlorophyll-a concentration describe the thermal conditions, water-mass characteristics, and phytoplankton-related environment at the time of observation. These variables were matched to pCO\textsubscript{2} by grid cell and month; their sources and coverage are listed in Table~\ref{tab:1}. Each record thus contains a location, date, environmental conditions, and observed pCO\textsubscript{2}. Salinity was bilinearly interpolated from a 0.5\ensuremath{^\circ} grid to the 0.25\ensuremath{^\circ} grid. Values were retained without unit conversion; the source NetCDF variable is labeled as absolute salinity (g\,kg$^{-1}$). Before splitting the data, satellite chlorophyll-a gaps were filled using adjacent months at the same cell and the eight surrounding cells in the same month, increasing the available records from 337,105 to 352,165. Remaining missing predictors were handled as described in Section~\ref{sec:methodology}, with imputation values and standardization parameters estimated from each training set. Supplementary Figure~S4 shows the spatial distributions of the environmental variables.

\begin{inlinetable}\centering\small
\caption{Data sources and coverage of the environmental covariates.}\label{tab:1}
\begin{tabularx}{\linewidth}{@{}p{.21\linewidth}Yr@{}}\toprule
Variable & Data source & Available records \\\midrule
Sea-surface temperature & NOAA OISST v2.1 \citep{Reynolds2007,Huang2020OISST} & 361,412 \\
Sea-surface salinity & IAP v0 \citep{Li2023IAP} & 348,733 \\
Chlorophyll-a & ESA OC-CCI v6.0 \citep{Sathyendranath2019,Sathyendranath2023} & 352,165 \\\bottomrule
\end{tabularx}
\par\smallskip\noindent\parbox{\linewidth}{\footnotesize Counts are available grid-month values after chlorophyll-a gap filling and before fold-specific imputation. Grid centers span 114.125--249.875\ensuremath{^\circ}E and 0.125--69.875\ensuremath{^\circ}N. SOCAT records have dataset quality grades A--D and WOCE quality flag 2.}
\end{inlinetable}

\begin{figure}[!htbp]\centering
\includegraphics[width=\linewidth]{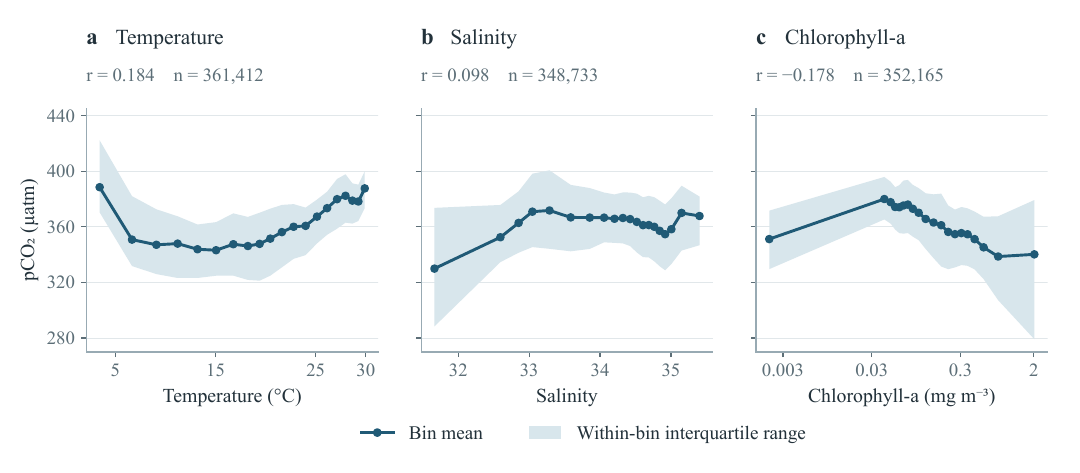}
\caption{Environmental covariates and pCO\textsubscript{2}: (a) sea-surface temperature, (b) sea-surface salinity, and (c) chlorophyll-a. Available covariate--response pairs are divided into 20 quantile bins for each covariate. Points show bin means, and shading indicates the 25th--75th percentiles of pCO\textsubscript{2}. The Pearson correlation $r$ and sample count $n$ use all available pairs. The chlorophyll-a axis is logarithmic: zeros enter the bins and correlation calculation, while positive bin means determine plotted positions.}\label{fig:covariates}
\end{figure}

All three environmental covariates had weak pooled linear correlations with pCO\textsubscript{2}, while binned means showed different patterns (Figure~\ref{fig:covariates}). Mean pCO\textsubscript{2} first decreased and then increased with temperature. Its relationship with salinity was relatively flat over the middle and upper ranges, whereas mean pCO\textsubscript{2} decreased across most chlorophyll-a concentration bins.

\begin{figure}[!htbp]\centering
\includegraphics[width=\linewidth]{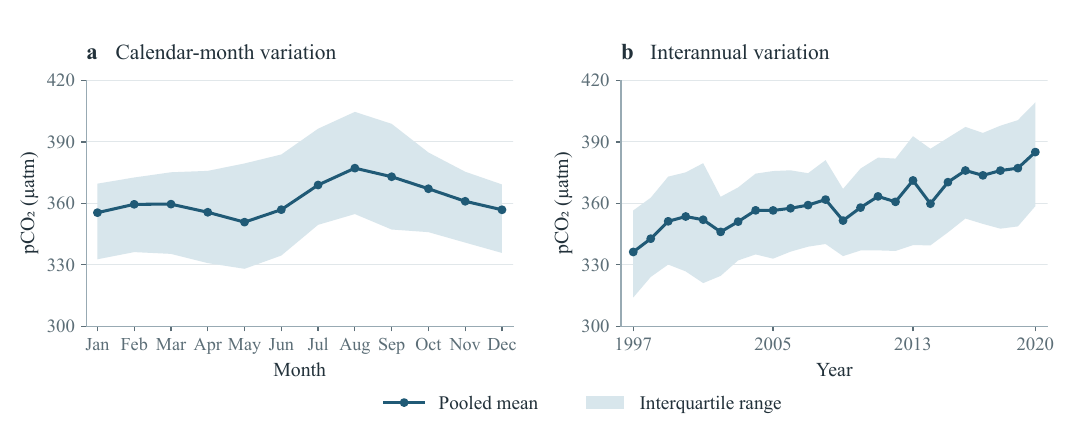}
\caption{Monthly and interannual variation in observed pCO\textsubscript{2}, summarized (a) by calendar month and (b) by year. Lines show means of available grid-month records; shading indicates the 25th--75th percentiles. Both panels include all 363,344 records. Summaries reflect sampling in each period without area weighting; 1997 includes July--December only.}\label{fig:temporal-observations}
\end{figure}

Figure~\ref{fig:temporal-observations} summarizes variation in the observations over time. The pCO\textsubscript{2} mean pooled by calendar month rose from 350.83~\ensuremath{\mu}atm in May to 377.19~\ensuremath{\mu}atm in August and then declined. Annual means fluctuated and reached higher values toward the end of the study period. The interquartile ranges show the dispersion of observations within each period.

\subsection{Evaluation protocols}\label{sec:spatial-validation}

Spatial holdout evaluates prediction at locations absent from training \citep{Roberts2017}. We first applied k-means to the grid-cell longitude and latitude, partitioning 73,331 locations into 1,000 local clusters. These clusters were randomly assigned to ten groups of 100 clusters. All months at a location remained in the same group. Clustering used ten initializations, with seed 42 for both clustering and group assignment. Each split used one group for testing, the next for validation, and the remaining eight for training, with group numbers following a cyclic order. Two of the ten groups were used for model development and eight for final evaluation, providing 297,494 test records at 58,900 locations. Each group comprises local clusters distributed across the study region. All models used the same splits and test records.

We also performed random ten-fold holdout of all grid-month records, allowing different months at one location to enter different sets. The two protocols differ in whether training can include observations from other months at a test location. Such shared locations are absent under spatial holdout but account for 92.48\% of test records under random holdout. This distinction separates prediction at new locations from reconstruction of missing months at previously sampled locations.

\subsection{Model settings and comparisons}\label{sec:baseline-metrics}

The comparison models were random forest (RF) \citep{Breiman2001}, XGBoost \citep{Chen2016}, a feedforward neural network (FNN), and GTNNWR \citep{Wu2021}. RF and XGBoost provide tree-based benchmarks, FNN directly learns the nonlinear relationship between target features and pCO\textsubscript{2}, and GTNNWR provides a spatiotemporal weighting benchmark. Baseline architectures, input configurations, and settings are documented in the reproduction materials.

Following Section~\ref{sec:methodology}, DDO-GTNNWR selects 32 neighbors and computes their weights using temporal and spatial dissimilarities together with pairwise spatiotemporal information. The model is fitted with Adam \citep{Kingma2015}; Table~\ref{tab:2} lists the principal training settings. In each fold, the checkpoint with the lowest validation RMSE is evaluated on the test set. XGBoost settings were informed by the first random fold, which remains included in the ten-fold summary.

\begin{inlinetable}\centering\small
\caption{Principal training settings for DDO-GTNNWR.}\label{tab:2}
\begin{tabularx}{\linewidth}{@{}p{.43\linewidth}Y@{}}\toprule
Setting & Specification \\\midrule
Optimizer; learning rate; batch size & Adam; 0.0003; 256 \\
Maximum epochs; early stopping & 600; 120 epochs without lower validation RMSE \\
Neighbors; pair-scoring input dimension & 32; 10 \\
Local ridge base penalty; leverage threshold & 0.001; 50 \\
Objective on the standardized scale & MSE + 0.001 $\times$ smoothness $-$ 0.01 $\times$ weight entropy \\\bottomrule
\end{tabularx}\end{inlinetable}

Performance is measured by $R^2$, RMSE, and MAE. Tables report the unweighted mean and sample standard deviation (SD) of test-fold metrics; RMSE and MAE are in \ensuremath{\mu}atm. To examine the dissimilarity combination, we also set all four combination coefficients to one, keeping the selected neighbors and pair-input definition unchanged. The two configurations have separately fitted scoring networks, whose weights and prediction errors are compared. Neural, local ridge, and combined outputs are also extracted from the same jointly trained model to compare the two prediction branches.

\section{Results}\label{sec:results}

\subsection{Overall predictive performance}

Table~\ref{tab:3} reports spatial holdout performance. DDO-GTNNWR achieved a mean $R^2$ of 0.7298, RMSE of 22.00~\ensuremath{\mu}atm, and MAE of 10.29~\ensuremath{\mu}atm, outperforming the four baselines on all three mean metrics. Its mean MAE was 1.109~\ensuremath{\mu}atm (9.7\%) lower than that of GTNNWR. Errors varied among test groups, but DDO-GTNNWR had lower MAE than all four baselines in each of the eight evaluation groups. Group-level results are included in the reproduction materials.

\begin{inlinetable}\centering\small
\caption{Predictive performance under spatial holdout. Values are means $\pm$ sample SD across eight evaluation groups in the ten-group partition. All models use the same 297,494 test records.}\label{tab:3}
\begin{tabularx}{\linewidth}{@{}p{.24\linewidth}*{3}{>{\centering\arraybackslash}X}@{}}\toprule
Model & $R^2$ & RMSE (\ensuremath{\mu}atm) & MAE (\ensuremath{\mu}atm) \\\midrule
RF & 0.7033 $\pm$ 0.0783 & 23.12 $\pm$ 7.23 & 11.79 $\pm$ 2.00 \\
XGBoost & 0.7026 $\pm$ 0.0680 & 23.11 $\pm$ 6.67 & 12.09 $\pm$ 1.83 \\
FNN & 0.6791 $\pm$ 0.0979 & 24.03 $\pm$ 7.90 & 12.14 $\pm$ 2.16 \\
GTNNWR & 0.6921 $\pm$ 0.0987 & 23.55 $\pm$ 8.11 & 11.40 $\pm$ 1.83 \\
DDO-GTNNWR & 0.7298 $\pm$ 0.0939 & 22.00 $\pm$ 7.68 & 10.29 $\pm$ 2.23 \\\bottomrule
\end{tabularx}\end{inlinetable}

All models had lower errors under random holdout than under spatial holdout (Table~\ref{tab:4}). DDO-GTNNWR reached a mean $R^2$ of 0.9186, with RMSE and MAE of 12.73 and 5.23~\ensuremath{\mu}atm, respectively. The corresponding errors for GTNNWR were 15.39 and 7.16~\ensuremath{\mu}atm. DDO-GTNNWR outperformed all four baselines on all three metrics in each random test fold.

\begin{inlinetable}\centering\small
\caption{Predictive performance under random holdout. Values are means $\pm$ sample SD across ten folds, covering 363,344 test records in total.}\label{tab:4}
\begin{tabularx}{\linewidth}{@{}p{.24\linewidth}*{3}{>{\centering\arraybackslash}X}@{}}\toprule
Model & $R^2$ & RMSE (\ensuremath{\mu}atm) & MAE (\ensuremath{\mu}atm) \\\midrule
RF & 0.8141 $\pm$ 0.0031 & 19.24 $\pm$ 0.32 & 10.14 $\pm$ 0.07 \\
XGBoost & 0.8180 $\pm$ 0.0040 & 19.04 $\pm$ 0.29 & 10.74 $\pm$ 0.08 \\
FNN & 0.8281 $\pm$ 0.0063 & 18.50 $\pm$ 0.48 & 9.69 $\pm$ 0.12 \\
GTNNWR & 0.8810 $\pm$ 0.0046 & 15.39 $\pm$ 0.42 & 7.16 $\pm$ 0.18 \\
DDO-GTNNWR & 0.9186 $\pm$ 0.0052 & 12.73 $\pm$ 0.48 & 5.23 $\pm$ 0.10 \\\bottomrule
\end{tabularx}\end{inlinetable}

\Needspace{5\baselineskip}
For outputs from the same jointly trained models, the combined prediction had a mean RMSE of 22.00~\ensuremath{\mu}atm, below those of local ridge regression (23.92~\ensuremath{\mu}atm) and the neural branch (25.42~\ensuremath{\mu}atm). Local ridge regression retained a slightly lower mean MAE than the combined output, at 10.20 versus 10.29~\ensuremath{\mu}atm.

\subsection{Spatial distribution of prediction error}

To compare performance under different training coverage, we grouped test records by the geographic distance from their location to the nearest training location. MAE increased across distance bins for both DDO-GTNNWR and GTNNWR (Table~\ref{tab:distance-errors}). Below 50~km, their MAE values were 9.58 and 10.06~\ensuremath{\mu}atm, respectively; at 200~km or more, they were 12.09 and 17.71~\ensuremath{\mu}atm. The difference relative to GTNNWR was larger at more distant test locations. The farthest bin contained 4,179 records, or 1.4\% of the spatial test set. In this bin, RF and XGBoost had MAE values of 12.01 and 11.99~\ensuremath{\mu}atm, respectively, close to the 12.09~\ensuremath{\mu}atm of DDO-GTNNWR.

\begin{inlinetable}\centering\small
\caption{MAE (\ensuremath{\mu}atm) by distance to the nearest training location.}\label{tab:distance-errors}
\setlength{\tabcolsep}{4pt}
\begin{tabularx}{\linewidth}{@{}p{.17\linewidth}*{6}{>{\centering\arraybackslash}X}@{}}\toprule
Distance & Records & RF & XGBoost & FNN & GTNNWR & \shortstack[c]{DDO-\\GTNNWR} \\\midrule
$<50$ km & 114,973 & 11.70 & 12.12 & 12.03 & 10.06 & 9.58 \\
50--$<100$ km & 127,179 & 12.09 & 12.33 & 12.40 & 11.93 & 10.78 \\
100--$<200$ km & 51,163 & 11.40 & 11.62 & 11.76 & 12.89 & 10.87 \\
$\geq200$ km & 4,179 & 12.01 & 11.99 & 13.90 & 17.71 & 12.09 \\\bottomrule
\end{tabularx}
\par\smallskip\noindent\parbox{\linewidth}{\footnotesize Distance is geographic, irrespective of observation month. Grid-month records receive equal weight within each bin, unlike the equal fold weighting in Table~\ref{tab:3}.}
\end{inlinetable}

\begin{figure}[!htbp]\centering
\includegraphics[width=\linewidth]{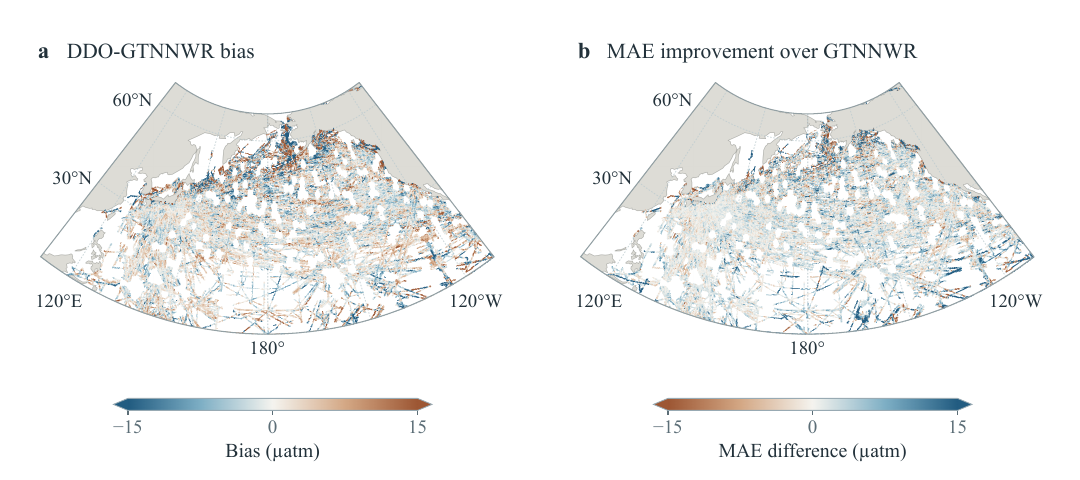}
\caption{Prediction errors at spatially held-out locations. (a) Site-mean signed bias for DDO-GTNNWR, calculated as mean prediction minus mean observation; blue indicates underprediction and brown overprediction. (b) Site-level MAE of GTNNWR minus that of DDO-GTNNWR; blue indicates lower error for DDO-GTNNWR and brown higher error. Both maps use the same 58,900 locations and test months. Color scales span $\pm15$~\ensuremath{\mu}atm, with values beyond this range shown in endpoint colors. Unsampled areas are not interpolated. Extent and projection match Figure~\ref{fig:sampling}.}\label{fig:spatial-errors}
\end{figure}

At each held-out location, signed bias was calculated as mean predicted pCO\textsubscript{2} minus mean observed pCO\textsubscript{2} over identical test months (Figure~\ref{fig:spatial-errors}a). Across locations, bias had a mean of $-0.46$~\ensuremath{\mu}atm, a median of 0.06~\ensuremath{\mu}atm, and an interquartile range of [$-3.31$, 3.26]~\ensuremath{\mu}atm. Site-level MAE was compared over the same months (Figure~\ref{fig:spatial-errors}b). DDO-GTNNWR had lower MAE than GTNNWR at 36,133 of the 58,900 locations (61.3\%).

\FloatBarrier
\subsection{Adaptive weighting and predictive performance}\label{sec:adaptive-weights}

\begin{table}[!htbp]\setlength{\tabledim}{0pt}\centering\small
\caption{Spatial holdout errors for fixed and adaptive coefficients (\ensuremath{\mu}atm).}\label{tab:adaptive-errors}
\setlength{\tabcolsep}{6pt}
\begin{tabularx}{\linewidth}{@{}p{.08\linewidth}*{6}{>{\centering\arraybackslash}X}@{}}\toprule
& \multicolumn{3}{c}{MAE} & \multicolumn{3}{c}{RMSE} \\
\cmidrule(lr){2-4}\cmidrule(l){5-7}
Group & Fixed & Adaptive & Difference & Fixed & Adaptive & Difference \\\midrule
3 & 8.343 & 8.144 & 0.199 & 14.062 & 14.023 & 0.039 \\
4 & 8.766 & 8.178 & 0.588 & 15.160 & 15.263 & $-0.104$ \\
5 & 8.447 & 8.204 & 0.243 & 17.425 & 16.961 & 0.463 \\
6 & 11.116 & 10.740 & 0.376 & 21.458 & 21.547 & $-0.090$ \\
7 & 10.005 & 10.132 & $-0.127$ & 19.864 & 20.663 & $-0.799$ \\
8 & 12.198 & 11.492 & 0.706 & 30.771 & 29.948 & 0.823 \\
9 & 10.910 & 10.731 & 0.178 & 21.019 & 21.049 & $-0.030$ \\
10 & 13.883 & 14.696 & $-0.812$ & 35.927 & 36.562 & $-0.634$ \\\midrule
Mean & 10.459 & 10.290 & 0.169 & 21.961 & 22.002 & $-0.041$ \\\bottomrule
\end{tabularx}
\par\smallskip\noindent\parbox{\linewidth}{\footnotesize Adaptive denotes DDO-GTNNWR. Differences are fixed minus adaptive; positive values indicate lower error for the adaptive configuration. Means give equal weight to the eight evaluation groups. The configurations use identical neighbors and pair inputs, with separately trained scoring networks. Differences are calculated before rounding.}
\end{table}

The fixed- and adaptive-coefficient comparison examines how the two weighting models distribute influence among unchanged neighbors. For a July 2010 test target at 48.875\ensuremath{^\circ}N, 158.625\ensuremath{^\circ}W, we compared weights for the same 32 neighbors. DDO-GTNNWR increased the weights of most July neighbors and reduced those of February and August neighbors. Both configurations assigned their largest weight to the same neighbor, increasing from 0.0418 to 0.0734. Aggregated by neighbor month, July's weight share increased from 45.0\% to 59.1\%, while August fell from 47.8\% to 35.5\% and February from 7.2\% to 5.4\%.

To examine other targets, we selected one record for January, April, July, and October in each spatial evaluation group, taking the lower median after sorting each group--month subset by row identifier. Of the resulting 32 targets, 30 had both same-month and other-month neighbors. Same-month weight share increased for four and decreased for 26.

Table~\ref{tab:adaptive-errors} relates these adjustments to test errors. Compared with the fixed-coefficient configuration, DDO-GTNNWR reduced MAE in six spatial groups and RMSE in three. Mean MAE was 0.169~\ensuremath{\mu}atm lower, whereas mean RMSE was 0.041~\ensuremath{\mu}atm higher.

\FloatBarrier
\section{Discussion}\label{sec:discussion}

\subsection{Dual-distance weighting and local prediction}

GTNNWR and GSTNNWR use network outputs to adjust regression coefficients, describing how relationships between environmental variables and the response vary across space and time \citep{Wu2021,Liu2024GSTNNWR}. DDO-GTNNWR jointly uses temporal and spatial dissimilarities to weight observations for each target, so seasonal and environmental conditions influence the use of local information. Target-dependent combination coefficients further adjust the contributions of the distance components. Neighbors at the same geographic distance or elapsed time can therefore receive different weights because their seasonal and environmental conditions differ. This directly links distance optimization to the observations used for local prediction.

In the multi-target comparison in Section~\ref{sec:adaptive-weights}, the weight share of same-month neighbors increased for some targets and decreased for others. Observations from the same month have the same seasonal phase, but their elapsed time and environmental differences relative to a target may still vary. The role of seasonal information in joint weighting therefore needs to be interpreted together with the other distance components. The same-month weight share describes the model's use of one category of neighbors, whereas prediction errors show how this use of information affects performance. In the fixed- and adaptive-coefficient comparison, the accuracy gain was mainly in mean MAE, while mean RMSE increased slightly. Each configuration had a separately trained scoring network, so the comparison describes the overall weighting performance after introducing target-dependent combinations.

Shared observation weights allow distance learning to contribute to both prediction branches: the neural branch aggregates neighbor features, while local ridge regression uses their measured responses to estimate a local relationship. These two sources of information are optimized under a common prediction objective. The lower RMSE of the combined output is consistent with using MSE as the main fitting term during training. Dual-distance weighting thus links learned observation relevance to local prediction, while the branch combination uses those observations to form the final estimate.

\subsection{Sampling coverage and application conditions}

The two holdout protocols represent different uses of shipboard data in reconstruction. Random holdout can use observations from other months at a test location, whereas spatial holdout removes every record at that location. Higher errors under spatial holdout reflect the reduction in local information when moving from sampled to unobserved locations. Random holdout is therefore closer to reconstructing missing months at sampled locations; spatial holdout addresses prediction at new locations.

Spatial groups comprise dispersed local clusters, and training locations can remain near test clusters. Approximately 39\% of spatial test records are within 50~km of the nearest training location. The distance groups in Table~\ref{tab:distance-errors} therefore complement the overall spatial holdout results by showing how performance varies with training coverage. Neighbor selection is also consequential in more sparsely sampled waters: the current procedure selects neighbors by geographic distance and elapsed time before learning weights within that candidate set. Environmental similarity affects the contribution of selected observations; records outside the candidate set do not enter prediction.

These experiments reconstruct historical surface-ocean conditions. Training neighbors may postdate a target, and satellite chlorophyll-a gap filling can use the following month's data. Forecasting would require chronological train--test splits and inputs available at prediction time. For other geographic processes with seasonal variation, the cycle length and environmental covariates should reflect the process being studied. Evaluation should likewise match the intended task, such as prediction at new locations or reconstruction of missing periods.

\section{Conclusions}\label{sec:conclusions}

This study presents DDO-GTNNWR, which incorporates seasonal periodicity and environmental similarity into spatiotemporal distance optimization and learns dissimilarity combination coefficients from target features. Its central contribution is to use temporal and spatial observation relationships jointly for local weighting, producing target-dependent observation weights within a selected neighborhood.

In the North Pacific surface-ocean pCO\textsubscript{2} case study, the model achieved better mean predictive metrics than the four baselines under both spatial and random holdout. Under spatial holdout, mean MAE was 9.7\% lower than that of GTNNWR. Neighbor-weight comparisons further showed how different weighting configurations used local observations. These findings support applying this distance-optimization framework to surface-ocean pCO\textsubscript{2} reconstruction and provide a basis for local prediction that accounts for seasonal variation and spatial environmental differences.

\subsection*{Funding}
This work was supported by the Research Start-up Foundation of the University of South China [grant number 200XQD036]; the Scientific Research Project funded by Hunan Provincial Department of Education [grant number 25B0395]; and the National Key Research and Development Program of China [grant number 2025YFC2511700].

\subsection*{Data and Code Availability}
The source datasets and their versions are identified in Section~\ref{sec:data-experiments}. The processed data and model code have not been publicly released.

\end{document}


\noindent\begin{minipage}{\linewidth}\captionsetup{type=figure}\centering\plateheading{Temporal dissimilarity}
\includegraphics[width=\linewidth,height=286bp,keepaspectratio,trim=0bp 9bp 0bp 6bp,clip]{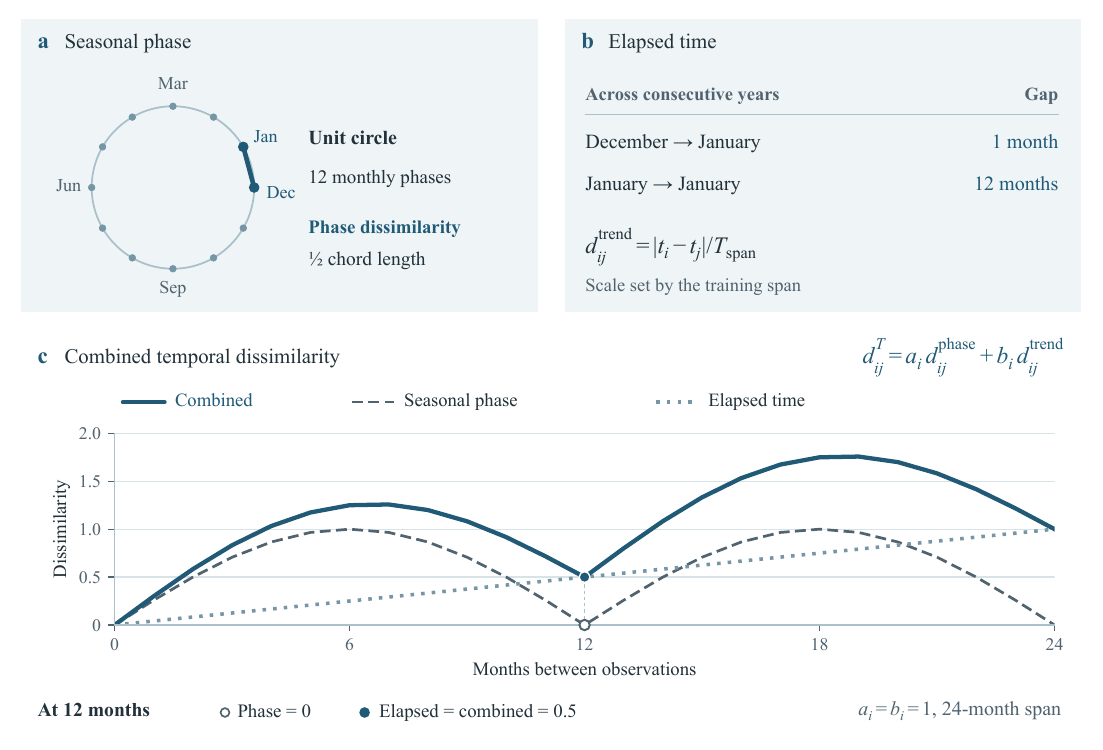}
\caption{Temporal dissimilarity between two observations. (a) Months lie on a unit circle. The phase dissimilarity equals half the chord length. (b) Dividing the absolute time gap in months by the training time span gives the elapsed-trend dissimilarity. (c) The curves illustrate a 24-month training span with $a_i=b_i=1$. At a 12-month gap, the phase dissimilarity is zero. The elapsed-trend dissimilarity and the combined temporal dissimilarity both equal 0.5. In the model, a network generates both positive coefficients from the target's features.}\label{fig:S1}
\end{minipage}\par
\par\vspace{8pt}
\noindent\begin{minipage}{\linewidth}\captionsetup{type=figure}\centering\plateheading{Spatial dissimilarity}
\includegraphics[width=\linewidth,height=267bp,keepaspectratio,trim=0bp 16bp 0bp 6bp,clip]{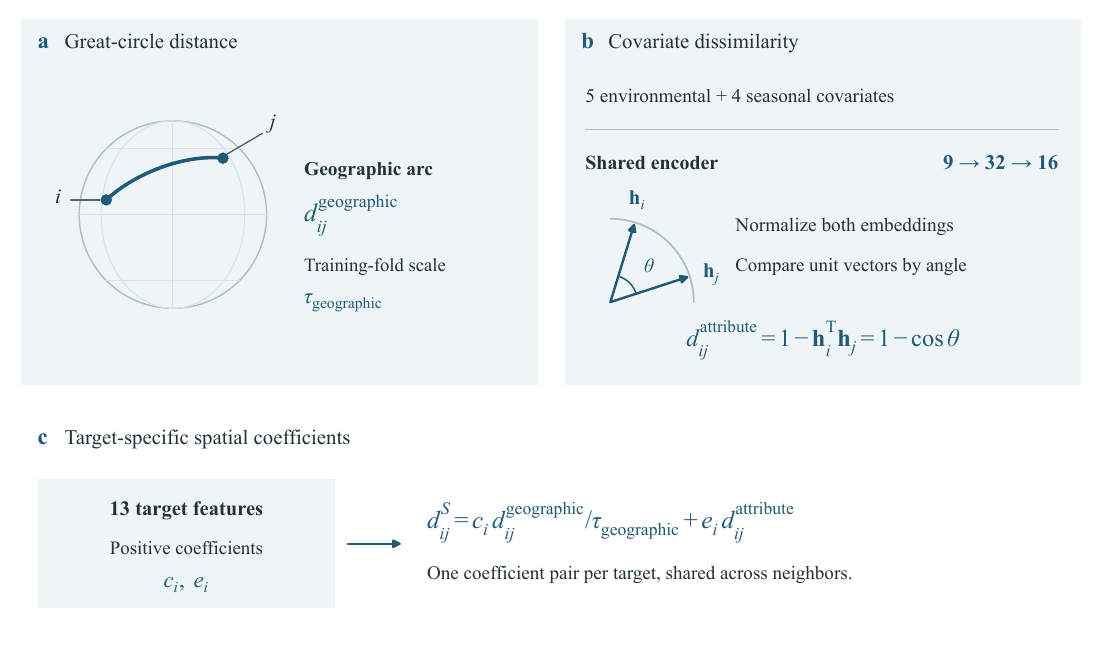}
\caption{Spatial dissimilarity between a target and a reference observation. (a) Great-circle distance is divided by the geographic scale estimated from training observations. Locations are schematic. (b) A shared network encodes five environmental and four seasonal covariates into 16 features. After normalization, one minus the inner product of the two feature vectors gives covariate dissimilarity. (c) The target’s 13 standardized features determine positive coefficients $c_i$ and $e_i$, shared across its selected neighbors.}\label{fig:S2}
\end{minipage}\par
\clearpage
\noindent\begin{minipage}{\linewidth}\captionsetup{type=figure}\centering\plateheading{From candidate observations to neighbor weights}
\includegraphics[width=\linewidth,height=263bp,keepaspectratio,trim=0bp 10bp 0bp 11bp,clip]{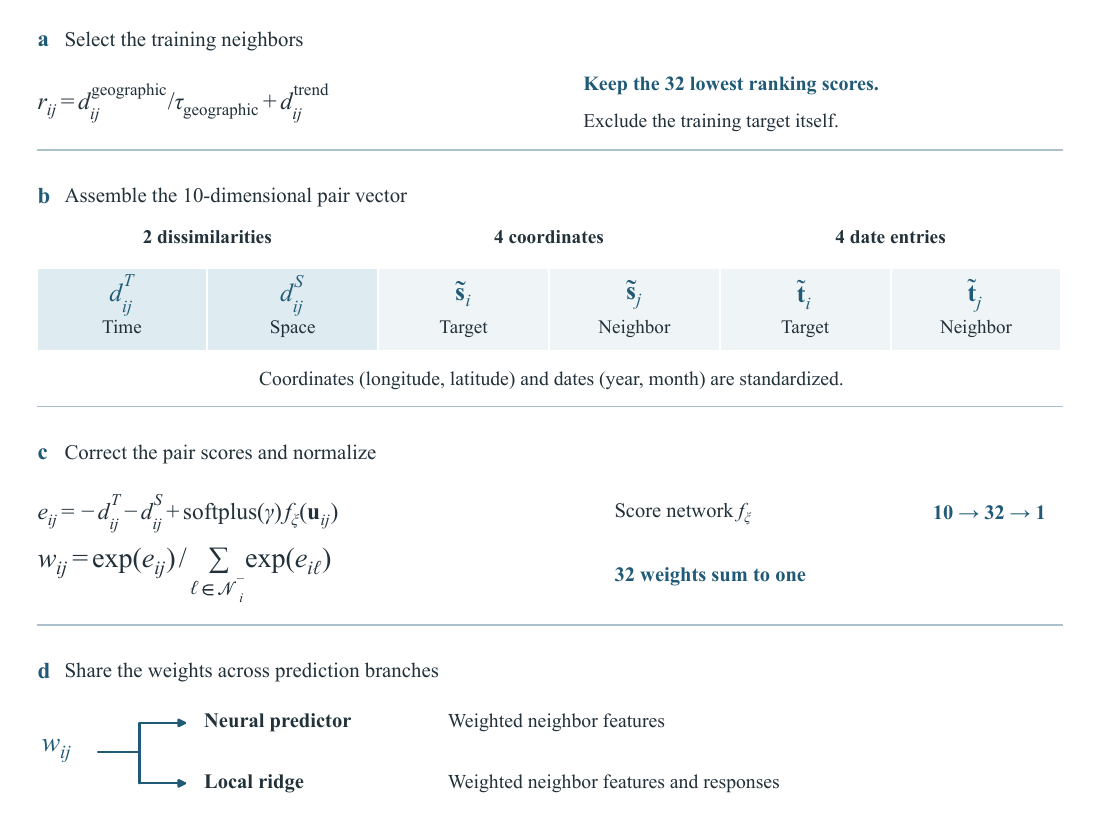}
\caption{Selection and weighting of reference observations. (a) We rank candidate training observations by the sum of scaled great-circle distance and elapsed-trend dissimilarity. The 32 observations with the lowest scores form the neighborhood. We exclude the target itself when it belongs to the training set. (b) The input to the neighbor-scoring network contains two dissimilarities, four coordinates and four date entries. Position and date entries are standardized. (c) The network adjusts each pair's distance-based score, and a softmax over the 32 scores produces the weights. (d) Both the neural predictor and the local ridge predictor use the same weights.}\label{fig:S3}
\end{minipage}\par
\par\vspace{8pt}
\noindent\begin{minipage}{\linewidth}\captionsetup{type=figure}\centering\plateheading{Spatial coverage of the observations and covariates}
\includegraphics[width=\linewidth,height=263bp,keepaspectratio,trim=0bp 5bp 0bp 14bp,clip]{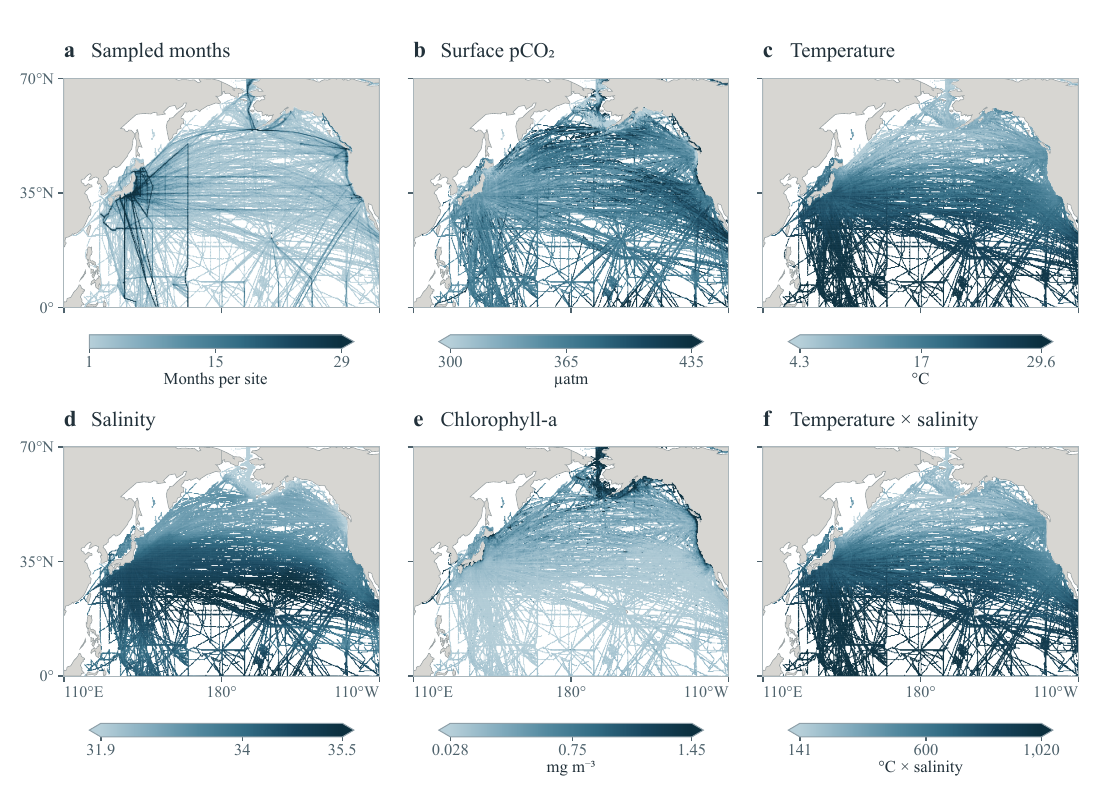}
\caption{Spatial coverage and observed fields in the North Pacific from July 1997 to December 2020. (a) Number of sampled months per location. (b--f) Location means for surface-ocean pCO\textsubscript{2}, temperature, salinity, chlorophyll-a and the temperature--salinity product, respectively. Each field uses its available observations. Points mark observed grid locations. Color scales saturate at the 2nd and 98th percentiles across locations. Gray shading indicates land (Natural Earth). White sea areas without points have no available value for the plotted field. Chlorophyll-a uses the satellite field after the gap filling described in Section 4.1.}\label{fig:S4}
\end{minipage}\par
\clearpage
\noindent\begin{minipage}{\linewidth}\captionsetup{type=figure}\centering\plateheading{Seasonal and interannual sampling}
\includegraphics[width=\linewidth,height=272bp,keepaspectratio,trim=0bp 2bp 0bp 20bp,clip]{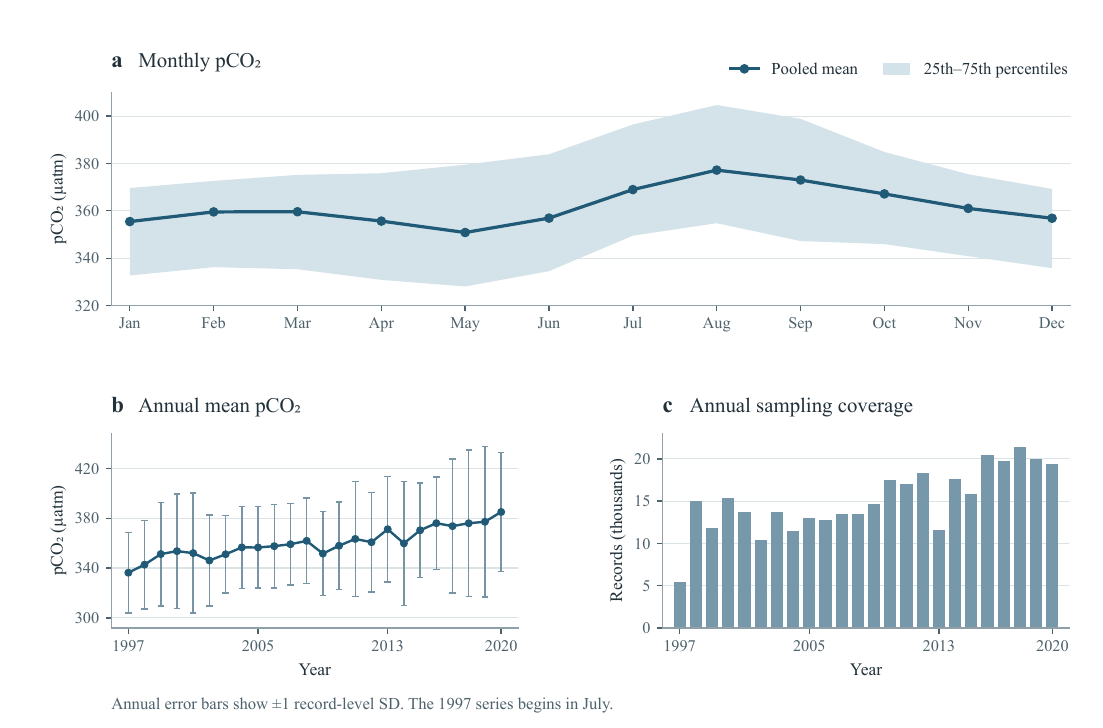}
\caption{Observed surface-ocean pCO\textsubscript{2} by month and year. (a) Mean and 25th to 75th percentiles of the grid-month records for each calendar month, pooled across years. (b) Annual mean $\pm$ one standard deviation, calculated across the grid-month records for that year. (c) Number of grid-month records per year. Each record receives equal weight. Observations in 1997 cover July to December only, and the locations sampled vary from year to year.}\label{fig:S5}
\end{minipage}\par
\par\vspace{8pt}
\noindent\begin{minipage}{\linewidth}\captionsetup{type=figure}\centering\plateheading{Covariates and observed surface-ocean pCO\textsubscript{2}}
\includegraphics[width=\linewidth,height=283bp,keepaspectratio,trim=0bp 4bp 0bp 12bp,clip]{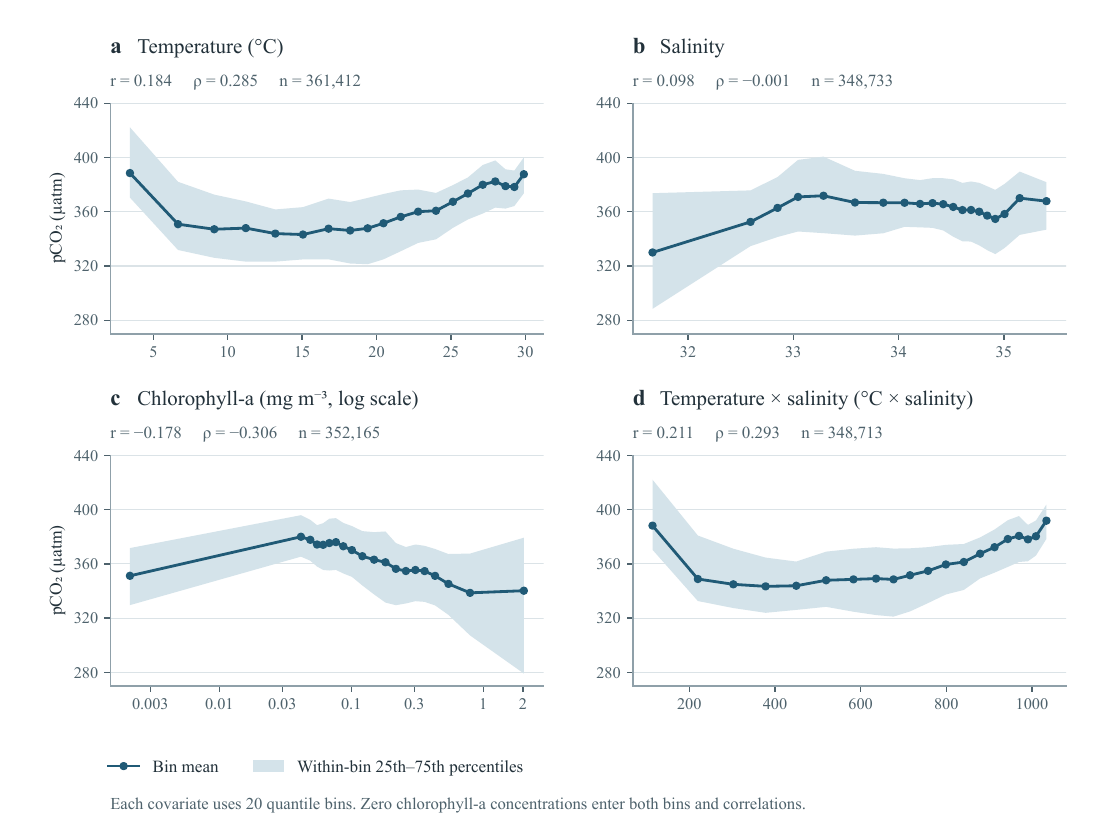}
\caption{Environmental covariates and observed surface-ocean pCO\textsubscript{2}. The four panels show temperature, salinity, chlorophyll-a and the temperature--salinity product. Each covariate is divided into 20 quantile bins. Points show bin means for the covariate and pCO\textsubscript{2}, and shading shows the within-bin interquartile range of pCO\textsubscript{2}. For each covariate, $r$ and $\rho$ denote the Pearson correlation and the Spearman rank correlation, respectively, and $n$ is the number of valid covariate--response pairs. The temperature--salinity product is calculated for each record before binning. Panel (c) plots positive bin means on a logarithmic chlorophyll-a axis. Original concentrations, including zeros, enter the bins and correlation calculations.}\label{fig:S6}
\end{minipage}\par